\documentclass[journal]{IEEEtran}
\usepackage[T1]{fontenc}
\usepackage[utf8]{inputenc}
\usepackage{amsmath,amssymb,amsfonts}
\usepackage{booktabs,tabularx,array}
\usepackage{graphicx}
\usepackage{tikz}
\usetikzlibrary{positioning,arrows.meta}
\usepackage{cite}
\usepackage[hidelinks]{hyperref}
\usepackage{xurl}
\usepackage{microtype}
\usepackage{placeins}
\providecommand{\tightlist}{\setlength{\itemsep}{0pt}\setlength{\parskip}{0pt}}
\newcolumntype{Y}{>{\raggedright\arraybackslash}X}

\title{Tactile-Based Robotic Object Manipulation: From Contact Perception and Sensorimotor Learning to Embodied Tactile Intelligence}
\author{Mohsen Kaboli,~\IEEEmembership{Senior Member,~IEEE}%
\thanks{Mohsen Kaboli is with the RoboTac Lab, Department of Electrical Engineering, Eindhoven University of Technology (TU/e), Eindhoven, The Netherlands, and with the Physical AI, Robotics, and Cognitive Vehicle Research Lab, BMW Group, Munich, Germany (e-mail: m.kaboli@tue.nl).}}
\begin{document}
\maketitle
\begin{abstract}
Robotic object manipulation in unstructured environments requires intelligent systems to perceive, interpret, and regulate physical interactions under uncertainty. Although significant advances in visual perception and robot learning have improved manipulation capabilities, vision alone cannot reliably characterize local contact conditions, friction, compliance, incipient slip, internal object dynamics, or physical interactions under occlusion. Tactile sensing provides complementary information that enables robots to infer object properties, estimate interaction states, adapt manipulation strategies, and anticipate the physical consequences of their actions. This review presents a unified perspective on tactile-based robotic object manipulation, encompassing tactile sensing technologies, contact representations, active and interactive perception, object property inference, grasp stabilization, dexterous manipulation, deformable and articulated object manipulation, and multimodal sensorimotor learning. Existing approaches are organized according to their functional roles within the perception--prediction--action loop, rather than solely according to sensing modalities or computational techniques. Particular attention is devoted to cross-modal learning, uncertainty-aware exploration, predictive contact modeling, tactile foundation models, and embodied world models. Furthermore, the review examines limitations in contemporary evaluation methodologies, including sensor-specific representations, insufficient cross-embodiment generalization, limited contact-rich benchmarks, and the lack of standardized measures of tactile information utility. Finally, a research roadmap is proposed toward generalizable embodied tactile intelligence, in which robots continuously acquire, integrate, predict, and exploit physical interaction information to achieve robust and adaptive manipulation across objects, environments, tasks, and embodiments.
\end{abstract}
\section{Introduction}\label{introduction}

Robotic manipulation represents a fundamental capability for intelligent autonomous systems operating in physical environments. Despite substantial advances in computer vision, motion planning, control, and robot learning, achieving human-like manipulation capabilities remains an open scientific and technological challenge. This limitation becomes particularly evident when robots interact with previously unseen objects, deformable materials, articulated mechanisms, cluttered environments, and objects with uncertain physical properties.

Humans exploit tactile information throughout virtually every stage of manipulation. Touch enables the identification of material properties, detection of contact transitions, regulation of grasping forces, estimation of object motion, and adaptation to unexpected disturbances. Importantly, tactile perception is not merely a passive sensing mechanism but an active sensorimotor process through which physical interactions generate information that subsequently influences action selection.

In contrast, many contemporary robotic manipulation systems remain predominantly vision-centric. Although visual sensing provides global information about object appearance, geometry, and spatial relationships, it cannot directly observe many interaction-dependent physical properties. Friction, local deformation, contact pressure, incipient slip, and weight distribution often become observable only through physical interaction.

Tactile-based robotic manipulation therefore requires the integration of several interdependent capabilities:

\begin{itemize}
\tightlist
\item
  Acquisition of spatially and temporally distributed contact information.
\item
  Estimation of object properties and interaction states.
\item
  Active selection of informative physical interactions.
\item
  Prediction of contact dynamics and manipulation outcomes.
\item
  Closed-loop adaptation of manipulation actions.
\item
  Generalization of learned tactile knowledge across objects, tasks, sensors, and robotic embodiments.
\end{itemize}

Early research established the importance of tactile descriptors, multimodal artificial skin, active object exploration, and knowledge transfer. Subsequent developments introduced interactive visuo-tactile perception, differentiable physical inference, learning-based manipulation policies, and self-supervised tactile representations.

Nevertheless, important scientific gaps remain. Many tactile perception systems are evaluated independently of manipulation performance. Learning-based approaches frequently depend on a particular sensor architecture, robotic platform, or object distribution. Moreover, relatively few systems explicitly model the relationship between physical interaction, information acquisition, prediction, and manipulation success.

This review addresses these limitations by organizing tactile robotic manipulation around a unified \textbf{perception--prediction--action framework}.

\subsection{Contributions of this review}\label{contributions-of-this-review}

The principal contributions of this review are:

\begin{enumerate}
\def\labelenumi{\arabic{enumi}.}
\tightlist
\item
  A functional taxonomy of tactile-based robotic manipulation, connecting sensing, perception, prediction, decision-making, and control.
\item
  A comparative analysis of tactile sensing technologies according to their manipulation utility.
\item
  A synthesis of active tactile perception, multimodal learning, object property inference, and closed-loop manipulation.
\item
  A critical examination of emerging tactile foundation models and action-conditioned world models.
\item
  A unified evaluation framework and research roadmap toward generalizable embodied tactile intelligence.
\end{enumerate}

\subsection{Relationship to existing reviews}\label{relationship-to-existing-reviews}

\begin{table*}[!t]
\centering\footnotesize
\caption{Relationship to existing reviews}
\begin{tabularx}{\textwidth}{@{}YYY@{}}
\toprule
\textbf{Existing research} & \textbf{Primary emphasis} & \textbf{Scope of the proposed review} \\
\midrule
Li et al., 2020~\cite{K14} & Tactile information, perception and action & Manipulation-centered sensorimotor intelligence \\
Robotic tactile perception of object properties, 2017 & Recognition of physical properties & Exploitation of inferred properties during manipulation \\
Shimonomura, 2019~\cite{Shimonomura2019} & Camera-based tactile sensors & Sensor-independent manipulation capabilities \\
Process-centric manipulation taxonomy, 2025 & Organization of manipulation skills & Integration of perception, prediction and skill learning \\
Forceful robotic foundation models, 2025 & Force-aware generalist policies & Distributed touch, active inference and predictive interaction \\
\bottomrule
\end{tabularx}
\end{table*}

These publications provide complementary foundations for the proposed survey.

\section{A unified framework for tactile robotic manipulation}\label{a-unified-framework-for-tactile-robotic-manipulation}

We define tactile-based robotic object manipulation as:

\emph{The process through which robotic systems exploit contact-generated sensory information to estimate, predict, and regulate physical interactions with objects to achieve task-specific objectives under uncertainty.}

This definition distinguishes tactile-based manipulation from tactile recognition alone. Recognizing an object's texture or stiffness becomes manipulation-relevant when the inferred information changes the robot's subsequent behavior.

\begin{figure}[!t]
\centering
\begin{tikzpicture}[node distance=5mm, every node/.style={font=\footnotesize,align=center}, block/.style={draw,rounded corners=2pt,text width=6.0cm,minimum height=9mm}, arr/.style={-{Stealth[length=2mm]}}]
\node[block,fill=black!5] (a) {\textbf{Physical environment}\\ Objects $\cdot$ Contacts $\cdot$ Dynamics};
\node[block,fill=teal!8,below=of a] (b) {\textbf{Multimodal sensing}\\ Touch $\cdot$ Vision $\cdot$ Proprioception};
\node[block,fill=teal!8,below=of b] (c) {\textbf{State and property inference}\\ Geometry $\cdot$ Friction $\cdot$ Force $\cdot$ Slip};
\node[block,fill=blue!7,below=of c] (d) {\textbf{Predictive world model}\\ Contact dynamics $\cdot$ Future states};
\node[block,fill=blue!7,below=of d] (e) {\textbf{Planning and policy learning}\\ Information gain $\cdot$ Task objectives};
\node[block,fill=orange!10,below=of e] (f) {\textbf{Adaptive manipulation control}\\ Grasp $\cdot$ Push $\cdot$ Insert $\cdot$ Reorient};
\foreach \x/\y in {a/b,b/c,c/d,d/e,e/f}{\draw[arr] (\x)--(\y);}
\draw[arr,dashed,teal] (f.east)--++(0.35,0)|-(a.east);
\draw[arr,dashed,blue] (e.west)--++(-0.3,0)|-(b.west);
\node[below=of f] {\textbf{Continuous sensorimotor learning}\\ Perceive $\to$ Predict $\to$ Act $\to$ Adapt};
\end{tikzpicture}
\caption{Proposed conceptual architecture connecting physical interaction, multimodal perception, predictive modeling and adaptive manipulation.}
\end{figure}
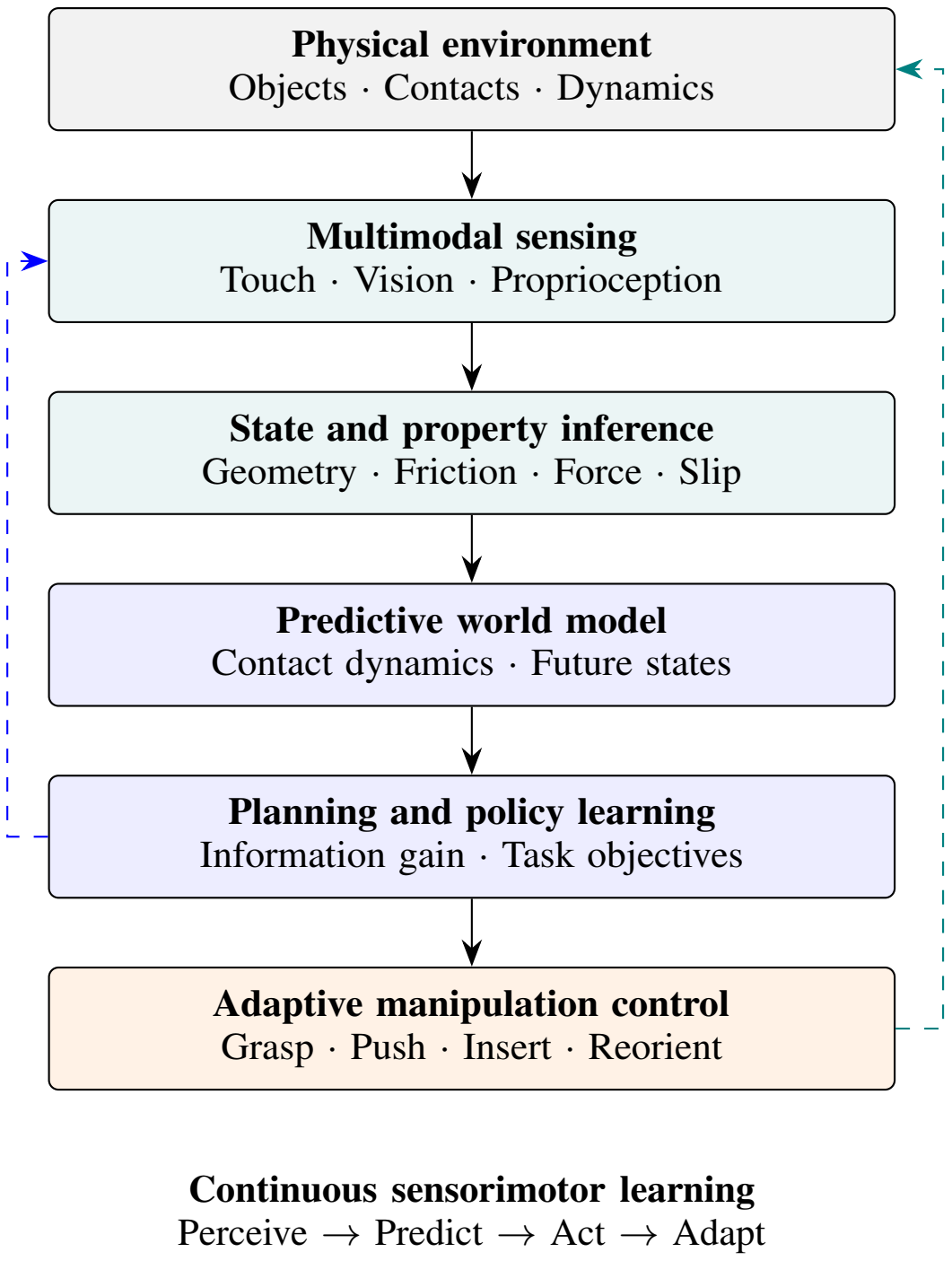

\subsection{Mathematical formulation}\label{mathematical-formulation}

Tactile-based manipulation can be formulated as a partially observable sequential decision-making problem.

Let the physical state at time \(t\) be

\[s_t=(q_t,x_t,\theta_t,c_t)\]

where \(q_t\) represents robot configuration, \(x_t\) represents object state, \(\theta_t\) represents physical object properties, and \(c_t\) represents contact conditions.

The robot receives multimodal observations:

\[o_t=(o_t^{v},o_t^{\tau},o_t^{p})\]

where the superscripts denote vision, touch, and proprioception, respectively.

The robot maintains a belief distribution over the underlying physical state:

\[b_t(s)=p(s_t=s\mid o_{1:t},a_{1:t-1})\]

A manipulation policy selects actions conditioned on this belief:

\[a_t\sim\pi(a_t\mid b_t,g)\]

where \(g\) denotes the manipulation objective.

An information-aware manipulation policy can optimize:

\[J(\pi)=\mathbb E_\pi\left[\sum_{t=0}^{H}\gamma^t\left(r_t+\lambda I_t-\beta C_t-\eta R_t\right)\right]\]

Here, \(r_t\) represents task reward, \(I_t\) denotes expected information gain, \(C_t\) represents interaction cost, and \(R_t\) denotes physical risk.

This formulation highlights an important characteristic of tactile intelligence: \textbf{robotic actions simultaneously modify the physical environment and acquire information about it.}

\subsection{Functional taxonomy}\label{functional-taxonomy}

\begin{table*}[!t]
\centering\footnotesize
\caption{Functional taxonomy}
\begin{tabularx}{\textwidth}{@{}YYY@{}}
\toprule
\textbf{Functional layer} & \textbf{Scientific objective} & \textbf{Representative outputs} \\
\midrule
Tactile sensing & Measure contact phenomena & Pressure, shear, vibration \\
Tactile perception & Interpret sensory observations & Contact location, texture, slip \\
Active perception & Acquire informative observations & Exploratory movements \\
Physical inference & Estimate latent object properties & Mass, stiffness, friction \\
Predictive modeling & Anticipate interaction outcomes & Future contact and object states \\
Planning & Select appropriate actions & Grasp and manipulation trajectories \\
Adaptive control & Regulate physical interaction & Stable and safe manipulation \\
Continual learning & Improve through experience & Transferable sensorimotor knowledge \\
\bottomrule
\end{tabularx}
\end{table*}

\section{Tactile sensing technologies for robotic manipulation}\label{tactile-sensing-technologies-for-robotic-manipulation}

Tactile sensors provide heterogeneous information about robot--object interactions. Their suitability depends on the physical quantities required by the manipulation task, the characteristics of the robot, and operational constraints.

\textbf{Vision-based tactile sensors}

High-resolution contact geometry, deformation and local motion estimation. Particularly suitable for fine manipulation and contact pose estimation, but dependent on optical and mechanical calibration.

\textbf{Capacitive tactile arrays}

Distributed pressure sensing with potential for flexible, conformable and large-area integration.

\textbf{Piezoresistive tactile sensors}

Relatively straightforward distributed force measurement, with challenges including hysteresis, drift and repeatability.

\textbf{Multimodal artificial robotic skin}

Distributed sensing of several physical quantities, supporting tactile exploration, whole-hand manipulation and whole-body interaction.

\textbf{Magnetic tactile sensors}

Estimation of deformation and multidirectional contact forces using magnetic-field changes.

\textbf{Neuromorphic tactile sensors}

Event-driven representation of dynamic contact information, offering potential advantages in latency, communication efficiency and energy consumption.

\subsection{Comparative analysis}\label{comparative-analysis}

\begin{table*}[!t]
\centering\footnotesize
\caption{Comparative analysis of tactile sensing technologies}
\begin{tabularx}{\textwidth}{@{}YYY@{}}
\toprule
\textbf{Technology} & \textbf{Principal advantages} & \textbf{Principal limitations} \\
\midrule
Optical & Fine spatial detail, contact geometry & Packaging, illumination, data processing \\
Capacitive & Conformability, distributed sensing & Electrical interference, parasitic capacitance \\
Piezoresistive & Simplicity, scalability & Drift, hysteresis \\
Piezoelectric & Dynamic events, vibration & Limited sustained static measurements \\
Magnetic & Multiaxis deformation sensing & Magnetic interference, calibration \\
Multimodal skin & Complementary physical information & Integration and synchronization complexity \\
Neuromorphic & Sparse events, low-latency potential & Hardware and algorithm maturity \\
\bottomrule
\end{tabularx}
\end{table*}

The contributions of Yogeswaran et al.~(2015)~\cite{K05}, Liu et al.~(2022)~\cite{K18}, and Sandamirskaya et al.~(2022)~\cite{K17}, co-authored by Kaboli, establish relevant connections between electronic skin, biologically inspired tactile sensing, and efficient neural information processing.

\subsection{Beyond camera-based tactile sensing}\label{beyond-camera-based-tactile-sensing}

A significant concern in contemporary tactile robotics is the tendency to treat high-resolution optical tactile sensing as synonymous with tactile intelligence.

Although optical tactile sensors provide rich local observations, they do not necessarily represent the most suitable solution for distributed sensing across dexterous hands, humanoid bodies, wearable devices, or large-area industrial manipulators.

Future tactile manipulation systems should therefore distinguish between sensor-dependent observation formats and sensor-independent physical interaction representations.

An effective tactile learning architecture should ideally accommodate pressure arrays, shear sensors, optical tactile images, distributed robotic skin, vibration measurements, and multimodal contact observations.

\section{Tactile perception and physical object property inference}\label{tactile-perception-and-physical-object-property-inference}

\subsection{Tactile representation learning}\label{tactile-representation-learning}

Tactile perception transforms raw sensor measurements into representations suitable for physical reasoning and manipulation. Historically, tactile perception methods relied on handcrafted features describing spatial pressure distributions, vibration signals, temporal contact patterns, and surface characteristics.

Kaboli et al.~(2015)~\cite{K01,K02,K04} investigated robust tactile descriptors for object property recognition using multimodal robotic skin. Related studies demonstrated in-hand object recognition and the reuse of previously acquired tactile experiences. Kaboli and Cheng (2018)~\cite{K12} subsequently investigated robust tactile representations for discriminating objects according to their textural properties.

These studies address a fundamental problem that remains relevant to contemporary tactile foundation models: extracting representations that preserve physically meaningful information while remaining robust to variations in interaction conditions.

Deep learning has expanded tactile representation capabilities through convolutional architectures, recurrent models, graph neural networks, transformers, and self-supervised learning. However, high classification performance does not necessarily imply that the underlying representation captures the physical information required for manipulation.

A manipulation-oriented tactile representation should satisfy five properties:

\begin{itemize}
\tightlist
\item
  \textbf{Physical grounding:} sensitivity to contact mechanics and object properties.
\item
  \textbf{Temporal consistency:} preservation of relevant changes during interaction.
\item
  \textbf{Sensor generalization:} robustness to heterogeneous tactile sensing technologies.
\item
  \textbf{Action conditioning:} representation of how observations change under different actions.
\item
  \textbf{Task relevance:} preservation of information required for decision-making and control.
\end{itemize}

\subsection{Object texture and material recognition}\label{object-texture-and-material-recognition}

Material and texture recognition provides information about surface characteristics that can influence grasp selection, force regulation, and manipulation strategies.

Early work by Kaboli et al.~(2015, 2016, 2018)~\cite{K02,K03,K06,K10} investigated tactile descriptors, in-hand texture recognition, and the reuse of prior tactile experiences. These studies demonstrated the relevance of active tactile exploration and transferable tactile knowledge.

However, texture recognition alone is insufficient to determine manipulation strategies. Surface texture, friction, compliance, and adhesion represent related but distinct physical properties. A textured object does not necessarily exhibit high friction, and visually or tactually similar materials may require different manipulation forces.

Future approaches should therefore move beyond categorical material recognition toward continuous physical property estimation and uncertainty-aware decision-making.

\subsection{Friction estimation and slip perception}\label{friction-estimation-and-slip-perception}

Slip perception is essential for stable grasping, especially when manipulating objects with unknown mass distributions, friction coefficients, or external disturbances.

Under a simplified Coulomb friction model, stable contact requires:

\[\|\mathbf f_t\|\leq\mu f_n\]

where \(\mathbf f_t\) is the tangential contact force, \(f_n\) is the normal force, and \(\mu\) is the friction coefficient.

Because friction and external disturbances are frequently unknown, tactile feedback enables robots to adapt grasping forces during manipulation.

Kaboli, Yao, and Cheng (2016)~\cite{K07} developed a tactile manipulation framework addressing slip correction, grasp-force regulation, deformation prevention, and uncertainty associated with changing centers of mass.

Yuan et al.~(2015)~\cite{Yuan2015} investigated shear, torsion, and incipient slip estimation using GelSight sensors. These research directions demonstrate complementary approaches to contact stability: direct force-based inference and deformation-based tactile perception.

\subsection{Mass and center-of-mass estimation}\label{mass-and-center-of-mass-estimation}

Object mass and center of mass influence manipulation stability, required contact forces, grasp selection, and rotational dynamics.

For a rigid object, the rotational dynamics around its center of mass may be expressed as:

\[\boldsymbol{\tau}_{C}=\mathbf I_C\dot{\boldsymbol{\omega}}+\boldsymbol{\omega}\times(\mathbf I_C\boldsymbol{\omega})\]

Tactile and proprioceptive observations obtained during lifting, tilting, pushing, or reorientation can support estimation of mass distribution and inertial properties.

Yao, Kaboli, and Cheng (2017)~\cite{K09} investigated tactile exploration and discrimination of object centers of mass. Dutta, Burdet, and Kaboli (2025)~\cite{K30} extended interactive physical property inference to include mass, stiffness, friction, shape, and center of mass through predictive visuo-tactile exploration.

These approaches illustrate a transition from isolated physical property estimation toward unified interactive inference.

\subsection{Shape reconstruction and pose estimation}\label{shape-reconstruction-and-pose-estimation}

Accurate object geometry and pose estimation are essential for grasp planning, contact selection, insertion, and dexterous manipulation.

Vision provides global geometric observations but is affected by occlusion, transparency, reflection, clutter, and limited viewpoints. Tactile sensing provides local geometric information that can complement incomplete visual observations.

Murali, Gentner, and Kaboli (2021)~\cite{K15} investigated active visuo-tactile point cloud registration. Murali et al.~(2022)~\cite{K19} subsequently addressed interactive object pose estimation in dense clutter. ACTOR, introduced by Murali, Porr, and Kaboli (2023)~\cite{K24}, investigated tactile exploration of transparent objects.

ViTract, developed by Dutta, Burdet, and Kaboli (2024)~\cite{K25}, employs active visuo-tactile interaction and compact shape representations for estimating previously unseen object geometries. Murali, Porr, and Kaboli (2025)~\cite{K29} further investigated shared visuo-tactile interactive perception for robust object pose estimation.

These developments highlight the importance of integrating geometric uncertainty into manipulation planning instead of assuming that complete object models are available before interaction.

\section{Active and interactive tactile perception}\label{active-and-interactive-tactile-perception}

\subsection{From passive perception to information-driven interaction}\label{from-passive-perception-to-information-driven-interaction}

Conventional perception systems estimate environmental properties from available observations. Active perception additionally determines which actions should be executed to obtain informative observations.

In tactile robotics, this distinction is particularly important because tactile measurements depend directly on contact location, applied force, motion direction, and interaction history.

An exploratory action can be selected by maximizing expected information gain:

\[a_t^*=\arg\max_{a\in\mathcal A}\left[H(b_t)-\mathbb E_{o_{t+1}}H(b_{t+1})\right]\]

where \(H(b_t)\) represents uncertainty associated with the robot's current belief.

However, maximizing information gain independently of manipulation objectives may result in unnecessary exploratory actions. A task-oriented approach should consider whether the acquired information is expected to improve manipulation success.

\subsection{Active tactile learning}\label{active-tactile-learning}

Kaboli et al.~(2017, 2019)~\cite{K08,K13} investigated active tactile object learning and discrimination using multimodal robotic skin. Related work by Kaboli, Feng, and Cheng (2018)~\cite{K10} addressed active tactile transfer learning, while Feng, Kaboli, and Cheng (2018)~\cite{K11} investigated the transfer of previously acquired knowledge to new objects.

These studies provide an early foundation for integrating exploration, knowledge reuse, and learning efficiency within tactile robotic systems.

Murali and Kaboli subsequently investigated information gain criteria for action selection~\cite{K16}, contributing to the systematic evaluation of exploratory manipulation strategies.

\subsection{Exploratory manipulation primitives}\label{exploratory-manipulation-primitives}

\begin{figure}[!t]
\centering
\begin{tabularx}{\columnwidth}{@{}YY@{}}
\textbf{Pressing} & \textbf{Sliding}\\ Compliance and stiffness & Texture and friction\\[4pt]
\textbf{Pushing} & \textbf{Lifting}\\ Shape and dynamics & Mass and stability\\[4pt]
\textbf{Rotating} & \textbf{Pulling}\\ Geometry and mass distribution & Articulation and constraints
\end{tabularx}
\caption{Illustrative exploratory manipulation primitives. These images are conceptual visual references, not original publication figures.}
\end{figure}

\subsection{Predictive interactive perception}\label{predictive-interactive-perception}

Predictive interactive perception extends active perception by estimating how potential actions will affect object states and future sensory measurements.

Dutta, Burdet, and Kaboli introduced the \emph{Push to Know!} framework in 2023~\cite{K23} and subsequently developed a more comprehensive predictive visuo-tactile interactive perception framework published in IEEE Transactions on Robotics in 2025~\cite{K30}.

The latter integrates graph-based interaction learning, differentiable filtering, physical property inference, and multistep information-driven exploration using pushing and pulling actions.

This research direction provides a conceptual bridge between traditional active perception, learned physical dynamics, and emerging tactile world models.

\section{Tactile-based grasping and manipulation}\label{tactile-based-grasping-and-manipulation}

\subsection{Grasp acquisition and stabilization}\label{grasp-acquisition-and-stabilization}

Vision-based grasp planning typically determines candidate grasp configurations before physical interaction. Tactile feedback enables these initial decisions to be evaluated and corrected after contact.

Calandra et al.~(2017)~\cite{Calandra2017} investigated tactile and visual observations for predicting grasp outcomes. Their subsequent work in 2018~\cite{Calandra2018} introduced an action-conditioned approach for learning grasp adjustment strategies from visuo-tactile measurements.

Kaboli, Yao, and Cheng (2016)~\cite{K07} demonstrated tactile feedback for grasp stabilization under varying object properties and changing mass distributions.

These studies illustrate complementary paradigms:

\begin{table*}[!t]
\centering\footnotesize
\caption{Grasp acquisition and stabilization paradigms}
\begin{tabularx}{\textwidth}{@{}YYY@{}}
\toprule
\textbf{Paradigm} & \textbf{Advantages} & \textbf{Limitations} \\
\midrule
Analytical grasp control & Physical interpretability & Dependence on contact models \\
Reactive tactile control & Fast disturbance compensation & Limited predictive capability \\
Learned grasp prediction & Reduced manual feature engineering & Data requirements \\
Learning-based regrasping & Adaptive contact adjustment & Generalization challenges \\
Predictive grasp control & Anticipatory behavior & Model accuracy and computation \\
\bottomrule
\end{tabularx}
\end{table*}

Future grasping systems should combine rapid tactile reflexes with predictive estimation of grasp stability and task-level reasoning.

\subsection{Dexterous in-hand manipulation}\label{dexterous-in-hand-manipulation}

Dexterous manipulation requires coordinated changes in contact locations, grasp configurations, object orientation, and applied forces.

Unlike conventional pick-and-place tasks, in-hand manipulation involves continuously evolving contact states, including sticking, sliding, rolling, contact loss, and contact establishment.

Hogan et al.~(2020)~\cite{Hogan2020} investigated tactile manipulation primitives integrating contact-state control and object-state tracking. Yang et al.~(2025)~\cite{Yang2025} introduced AnyRotate, demonstrating multi-axis in-hand object rotation through dense tactile sensing and simulation-to-reality policy transfer.

A central challenge is that dexterous manipulation may require controlled sliding rather than slip prevention. Consequently, tactile control should differentiate desirable contact transitions from unintended grasp instability.

\subsection{Nonprehensile manipulation}\label{nonprehensile-manipulation}

Nonprehensile manipulation includes pushing, sliding, pivoting, and environmental contact exploitation.

These actions are particularly useful for large, heavy, unfamiliar, or difficult-to-grasp objects. They also provide opportunities to infer object dynamics before grasp acquisition.

The predictive interaction frameworks of Dutta, Burdet, and Kaboli~\cite{K23,K30} provide relevant examples of nonprehensile manipulation being used both to acquire physical information and to support subsequent manipulation objectives.

Future research should investigate how learned contact models can support planning across combinations of prehensile and nonprehensile manipulation.

\subsection{Deformable object manipulation}\label{deformable-object-manipulation}

Deformable objects introduce challenges arising from high-dimensional configurations, nonlinear dynamics, changing contact geometry, and uncertain material properties.

Examples include textiles, soft packages, food, cables, biological tissues, and containers with moving contents.

Kaboli, Yao, and Cheng (2016)~\cite{K07} addressed the manipulation of deformable objects with dynamic centers of mass, integrating tactile slip detection and deformation-aware grasp regulation.

A general objective for deformable object manipulation can be formulated as:

\[\min_{\pi}\mathbb E\left[L_{\mathrm{task}}+\lambda_1 L_{\mathrm{damage}}+\lambda_2 L_{\mathrm{slip}}+\lambda_3 L_{\mathrm{energy}}\right]\]

The objective emphasizes that task success must be balanced against object damage, unintended contact transitions, and energy consumption.

Future systems require representations that combine local tactile deformation measurements with global estimates of object configuration.

\subsection{Articulated object manipulation}\label{articulated-object-manipulation}

Articulated objects, including doors, drawers, tools, and mechanisms, require robots to infer kinematic constraints that may not be observable through vision alone.

Interactive tactile observations can support estimation of joint axes, motion limits, resistance, friction, and changes in articulation.

Dutta, Burdet, and Kaboli (2024)~\cite{K37} investigated interactive visuo-tactile learning for estimating properties of articulated objects, representing an extension of tactile inference beyond rigid object recognition.

The major research challenge is to integrate articulation estimation, force constraints, predictive dynamics, and manipulation control into a unified architecture.

\subsection{Contact-rich assembly and insertion}\label{contact-rich-assembly-and-insertion}

Contact-rich assembly includes peg-in-hole insertion, connector mating, fastening, tool use, and component alignment.

Tactile information can enable the robot to detect local misalignment, estimate contact directions, identify jamming, and regulate interaction forces.

Traditional approaches rely on impedance control, force control, and predefined compliant motion strategies. Learning-based approaches can adapt these behaviors to uncertain geometry and environmental variation.

Nevertheless, reliable industrial deployment requires more than success in laboratory demonstrations. It requires repeatability, robustness to manufacturing tolerances, sensor durability, limited cycle times, fault recovery, and predictable safety behavior.

\section{Multimodal robot learning}\label{multimodal-robot-learning}

\subsection{Visuo-tactile sensory integration}\label{visuo-tactile-sensory-integration}

Vision and touch provide fundamentally complementary information.

\begin{table*}[!t]
\centering\footnotesize
\caption{Visuo-tactile sensory integration}
\begin{tabularx}{\textwidth}{@{}YYY@{}}
\toprule
\textbf{Physical information} & \textbf{Vision} & \textbf{Touch} \\
\midrule
Global geometry & Strong & Local \\
Contact pressure & Indirect & Direct or calibrated inference \\
Surface appearance & Strong & Limited \\
Friction & Indirect & Interaction-dependent \\
Local deformation & Sometimes observable & Strong \\
Incipient slip & Often difficult & Strong with suitable sensing \\
Transparent objects & Challenging & Contact geometry available \\
Occluded contact states & Limited & Observable at instrumented contacts \\
Mass and stiffness & Indirect & Interaction-dependent \\
\bottomrule
\end{tabularx}
\end{table*}

Multimodal fusion should not assume that one modality is consistently more informative than another. The importance of each modality varies according to the manipulation phase, environmental conditions, and underlying physical uncertainty.

\subsection{Cross-modal transfer learning}\label{cross-modal-transfer-learning}

Murali et al.~(2022)~\cite{K20} investigated deep active cross-modal visuo-tactile transfer learning for robotic object recognition. Earlier contributions by Kaboli, Feng, and Cheng investigated the transfer of tactile experiences across previously encountered and unseen objects.

These approaches establish relevant foundations for contemporary multimodal representation learning.

A general cross-modal learning objective may combine representation alignment with modality-specific physical information preservation:

\[\mathcal L=\mathcal L_{\mathrm{alignment}}+\alpha\mathcal L_{\mathrm{physical}}+\beta\mathcal L_{\mathrm{prediction}}\]

Alignment alone may suppress tactile-specific information that has no directly corresponding visual feature. Consequently, successful multimodal representations should preserve both shared and complementary information.

\subsection{Learning from demonstrations}\label{learning-from-demonstrations}

Imitation learning enables robots to acquire manipulation strategies from human demonstrations or expert controllers.

Tactile demonstrations provide information about contact transitions, applied forces, grasp adjustments, and interaction timing. However, transferring demonstrations between human and robotic embodiments remains challenging because of differences in morphology, sensing, actuation, and degrees of freedom.

Human tactile data should therefore be represented through transferable physical interaction variables rather than directly mapped joint trajectories whenever possible.

\subsection{Reinforcement learning}\label{reinforcement-learning}

Reinforcement learning enables tactile manipulation policies to optimize behavior through repeated interaction.

Tactile observations can improve state estimation, enable reward shaping, and support recovery from unstable contact conditions.

Nevertheless, real-world exploration is expensive and may damage objects, sensors, or robotic hardware. Simulation-based training, offline reinforcement learning, safe exploration, and model-based methods represent promising alternatives.

TacSL~\cite{TacSL2025} provides a relevant example of integrating visuo-tactile sensor simulation, contact-rich learning environments, and simulation-to-reality policy transfer.

\section{From tactile representation learning to foundation models}\label{from-tactile-representation-learning-to-foundation-models}

\subsection{Tactile foundation models}\label{tactile-foundation-models}

The development of self-supervised learning and large-scale multimodal models has motivated increasing interest in general-purpose tactile representations.

Sparsh, introduced by Higuera et al.~\cite{Higuera2025}, investigates self-supervised tactile representations across several vision-based tactile sensors and downstream tasks.

Such approaches reduce dependence on manually annotated tactile datasets and task-specific feature engineering.

However, the term \emph{tactile foundation model} should be used carefully. A model trained on several optical tactile sensors does not necessarily generalize to capacitive, piezoresistive, magnetic, neuromorphic, or distributed artificial skin technologies.

\subsection{Proposed levels of tactile model generality}\label{proposed-levels-of-tactile-model-generality}

\begin{figure}[!t]
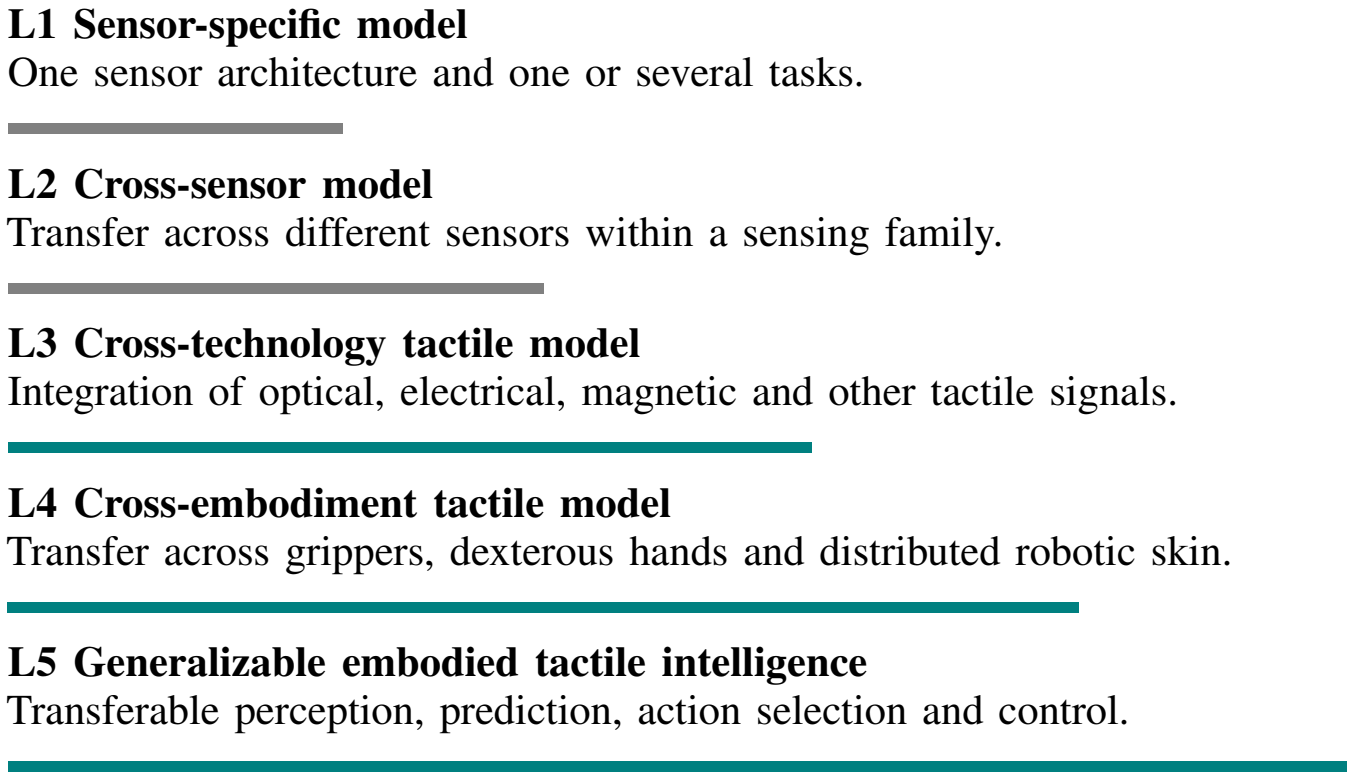

\centering
\begin{minipage}{\columnwidth}\footnotesize
\textbf{L1 Sensor-specific model}\\ One sensor architecture and one or several tasks.\\
\textcolor{gray}{\rule{.25\linewidth}{2pt}}\\[3pt]
\textbf{L2 Cross-sensor model}\\ Transfer across different sensors within a sensing family.\\
\textcolor{gray}{\rule{.40\linewidth}{2pt}}\\[3pt]
\textbf{L3 Cross-technology tactile model}\\ Integration of optical, electrical, magnetic and other tactile signals.\\
\textcolor{teal}{\rule{.60\linewidth}{2pt}}\\[3pt]
\textbf{L4 Cross-embodiment tactile model}\\ Transfer across grippers, dexterous hands and distributed robotic skin.\\
\textcolor{teal}{\rule{.80\linewidth}{2pt}}\\[3pt]
\textbf{L5 Generalizable embodied tactile intelligence}\\ Transferable perception, prediction, action selection and control.\\
\textcolor{teal}{\rule{\linewidth}{2pt}}
\end{minipage}
\caption{Proposed taxonomy of tactile model generality. Levels describe conceptual capabilities rather than measured performance.}
\end{figure}

This taxonomy distinguishes general-purpose tactile representations from general-purpose tactile intelligence.

The historical progression from tactile descriptors and active transfer learning toward cross-modal representations provides important scientific foundations for the development of more general tactile models.

\subsection{Requirements for next-generation tactile foundation models}\label{requirements-for-next-generation-tactile-foundation-models}

Future tactile foundation models should incorporate heterogeneous sensing technologies, large-scale interaction trajectories, physical property supervision, sensor morphology, temporal contact dynamics, uncertainty estimation, and action-conditioned prediction.

Training data should represent not only successful manipulation but also failed grasps, slip events, contact transitions, object deformation, and recovery behaviors.

The central objective should be to learn transferable representations of physical interaction rather than simply reproducing sensor-specific observations.

\section{Tactile world models and predictive manipulation}\label{tactile-world-models-and-predictive-manipulation}

\subsection{Action-conditioned physical prediction}\label{action-conditioned-physical-prediction}

A tactile world model predicts the consequences of candidate actions on future physical and sensory states.

Let \(z_t\) denote a latent representation of the current interaction state. A learned transition model can be formulated as:

\[p_\theta(z_{t+1}\mid z_t,a_t)\]

with a tactile observation model:

\[p_\phi(o^\tau_{t+1}\mid z_{t+1})\]

Such a model enables the robot to evaluate potential actions before executing them.

Importantly, a tactile world model should not be evaluated exclusively through its ability to generate realistic tactile images. It must preserve physically meaningful information associated with contact forces, deformation, friction, slip, and manipulation outcomes.

\subsection{Relationship between predictive perception and tactile world models}\label{relationship-between-predictive-perception-and-tactile-world-models}

\begin{table*}[!t]
\centering\footnotesize
\caption{Relationship between predictive perception and tactile world models}
\begin{tabularx}{\textwidth}{@{}YYY@{}}
\toprule
\textbf{Capability} & \textbf{Predictive interactive perception} & \textbf{Tactile world models} \\
\midrule
Object property inference & Central objective in many methods & Explicit or implicit \\
Contact dynamics & Physical or learned model & Learned or hybrid transition model \\
Action prediction & Candidate action evaluation & Multistep imagined trajectories \\
Uncertainty & Frequently explicit & Architecture-dependent \\
Information-driven exploration & Often explicit & Can be integrated \\
Manipulation planning & Model-based inference & Latent-space planning or policy learning \\
\bottomrule
\end{tabularx}
\end{table*}

The predictive framework of Dutta, Burdet, and Kaboli (2025)~\cite{K30} provides an important connection to this emerging research direction through its combination of learned interaction models, recursive inference, physical property estimation, and information-driven action selection.

It should be discussed as a precursor or complementary approach to tactile world modeling, without retroactively labeling it as a large-scale foundation model.

\subsection{Emerging research in 2026}\label{emerging-research-in-2026}

Several recent preprints investigate tactile world modeling from complementary perspectives.

\begin{table*}[!t]
\centering\footnotesize
\caption{Emerging research in 2026}
\begin{tabularx}{\textwidth}{@{}YY@{}}
\toprule
\textbf{Research} & \textbf{Main research direction} \\
\midrule
TouchWorld~\cite{Zhou2026} & Predictive and reactive tactile dexterous manipulation \\
ViTacWorld~\cite{Huang2026} & Action-conditioned visuo-tactile trajectory prediction \\
DexTouch-WM~\cite{Qin2026} & Transferable tactile dynamics learned using human interaction data \\
TacForeSight~\cite{Zang2026} & Force-conditioned prediction of tactile contact evolution \\
\bottomrule
\end{tabularx}
\end{table*}

These studies suggest increasing interest in predictive tactile learning, hierarchical control, synthetic trajectory generation, and human-to-robot knowledge transfer. Their reported results should be distinguished from independently validated or peer-reviewed evidence because the retrieved versions are preprints.

\subsection{Predictive and reactive control architectures}\label{predictive-and-reactive-control-architectures}

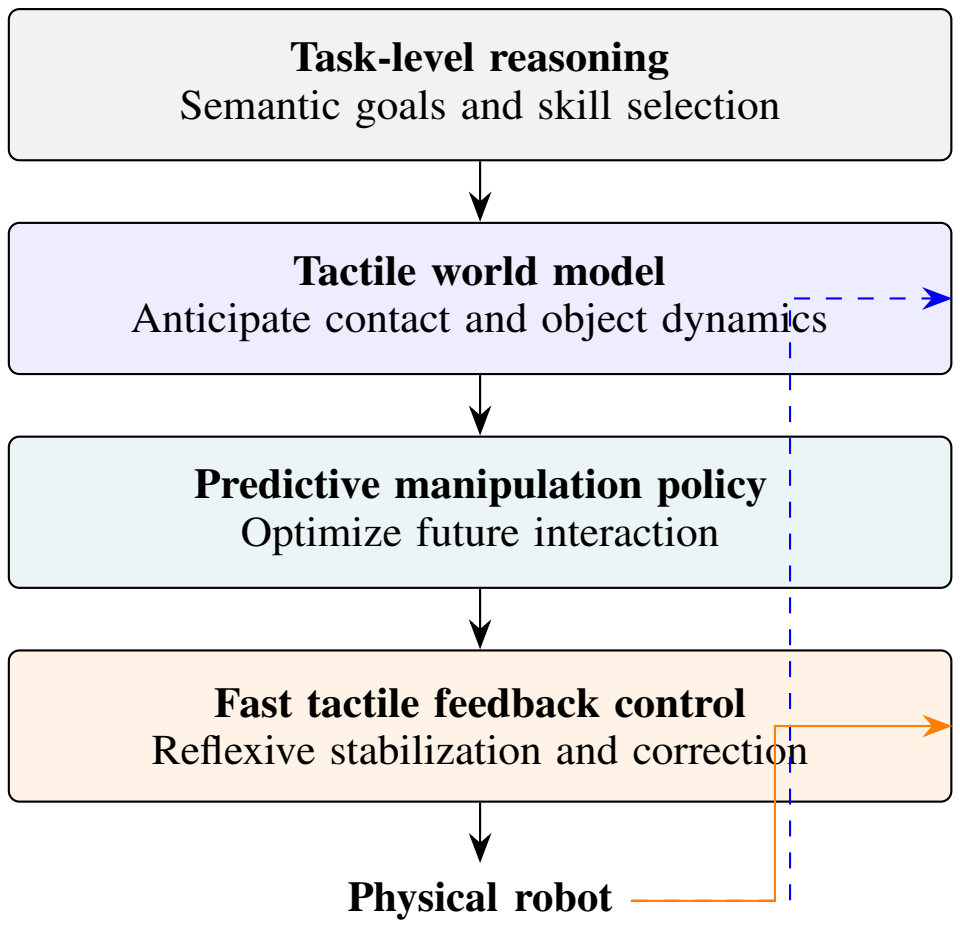
\begin{figure}[!t]
\centering
\begin{tikzpicture}[node distance=4mm, every node/.style={font=\footnotesize,align=center}, block/.style={draw,rounded corners=2pt,text width=6cm,minimum height=10mm}, arr/.style={-{Stealth[length=2mm]}}]
\node[block,fill=black!5] (a) {\textbf{Task-level reasoning}\\ Semantic goals and skill selection};
\node[block,fill=blue!7,below=of a] (b) {\textbf{Tactile world model}\\ Anticipate contact and object dynamics};
\node[block,fill=teal!8,below=of b] (c) {\textbf{Predictive manipulation policy}\\ Optimize future interaction};
\node[block,fill=orange!10,below=of c] (d) {\textbf{Fast tactile feedback control}\\ Reflexive stabilization and correction};
\node[below=of d] (e) {\textbf{Physical robot}};
\foreach \x/\y in {a/b,b/c,c/d,d/e}{\draw[arr] (\x)--(\y);}
\draw[arr,dashed,blue] (e.east)--++(1.05,0)|-(b.east);
\draw[arr,orange] (e.east)--++(0.95,0)|-(d.east);
\end{tikzpicture}
\caption{Proposed hierarchical architecture combining task-level reasoning, predictive tactile modeling and rapid contact feedback.}
\end{figure}

Physical interaction occurs across multiple temporal scales. Task planning may operate relatively slowly, whereas slip correction and disturbance rejection require rapid feedback.

Consequently, a single monolithic policy may be insufficient to address the complete range of tactile manipulation requirements.

Hierarchical architectures should integrate semantic reasoning, predictive physical models, manipulation skill generation, and local reactive control.

\section{Tactile sensing for humanoid and whole-body manipulation}\label{tactile-sensing-for-humanoid-and-whole-body-manipulation}

Humanoid robots require tactile sensing capabilities extending beyond instrumented fingertips.

Human manipulation frequently exploits contact involving fingers, palms, forearms, elbows, and other body surfaces. Whole-body tactile sensing can similarly enable robots to distribute interaction forces, detect unexpected environmental contacts, support large-object manipulation, and coordinate complex physical interactions.

Research on multimodal artificial skin, flexible electronic skin, and neuromorphic robotic sensing provides relevant foundations for this direction, including contributions by Yogeswaran et al.~(2015)~\cite{K05}, Liu et al.~(2022)~\cite{K18}, and Sandamirskaya et al.~(2022)~\cite{K17}.

The integration of large-area tactile sensing presents distinct scientific challenges:

\begin{itemize}
\tightlist
\item
  Distributed and heterogeneous contact representations.
\item
  Real-time processing of high-dimensional tactile observations.
\item
  Estimation of multiple simultaneous contact locations.
\item
  Coordination of whole-body dynamics and contact constraints.
\item
  Robust communication and energy-efficient tactile computation.
\end{itemize}

Graph-based representations may provide a suitable mechanism for integrating tactile information across robotic body surfaces while preserving spatial relationships between sensing elements.

\section{Comparative analysis of representative research}\label{comparative-analysis-of-representative-research}

The following table organizes representative contributions according to their principal scientific objectives. It is not a quantitative performance ranking because the studies use heterogeneous sensors, tasks, datasets, and evaluation protocols.

\begin{table*}[!t]
\centering\footnotesize
\caption{Comparative analysis of representative research}
\begin{tabularx}{\textwidth}{@{}YYYY@{}}
\toprule
\textbf{Study} & \textbf{Year} & \textbf{Main contribution} & \textbf{Scientific category} \\
\midrule
Kaboli et al. & 2015 & Multimodal tactile feature descriptors & Tactile perception \\
Yogeswaran et al. & 2015 & Electronic skin materials and technologies & Tactile hardware \\
Yuan et al. & 2015 & Shear and slip measurement & Contact perception \\
Kaboli et al. & 2016 & Reuse of prior tactile experiences & Transfer learning \\
Kaboli et al. & 2016 & Manipulation with dynamic center of mass & Adaptive manipulation \\
Kaboli et al. & 2017 & Active tactile object learning & Active perception \\
Yao et al. & 2017 & Center-of-mass exploration & Physical inference \\
Calandra et al. & 2017 & Tactile grasp outcome prediction & Grasp learning \\
Feng et al. & 2018 & Prior tactile knowledge transfer & Transfer learning \\
Kaboli et al. & 2018 & Active tactile transfer learning & Active learning \\
Kaboli and Cheng & 2018 & Robust tactile descriptors & Representation learning \\
Calandra et al. & 2018 & Visuo-tactile regrasping & Adaptive grasping \\
Kaboli et al. & 2019 & Active object discrimination and search & Interactive perception \\
Li et al. & 2020 & Tactile perception and action review & Scientific synthesis \\
Hogan et al. & 2020 & Tactile manipulation primitives & Dexterous manipulation \\
Murali et al. & 2021 & Active visuo-tactile registration & Pose estimation \\
Murali and Kaboli & 2021 & Information gain evaluation & Active exploration \\
Murali et al. & 2022 & Object pose estimation in clutter & Multimodal perception \\
Murali et al. & 2022 & Cross-modal tactile transfer & Multimodal learning \\
Liu et al. & 2022 & Neuro-inspired electronic skin & Tactile hardware \\
\bottomrule
\end{tabularx}
\end{table*}

\begin{table*}[!t]
\centering\footnotesize
\caption{Comparative analysis of representative research (continued)}
\begin{tabularx}{\textwidth}{@{}YYYY@{}}
\toprule
\textbf{Study} & \textbf{Year} & \textbf{Main contribution} & \textbf{Scientific category} \\
\midrule
Sandamirskaya et al. & 2022 & Neuromorphic robotic computing & Efficient intelligence \\
Dutta et al. & 2023 & Push to Know! & Physical inference \\
Murali et al. & 2023 & ACTOR transparent object reconstruction & Active reconstruction \\
Gentner et al. & 2023 & Robust point cloud registration & Geometric estimation \\
Dutta et al. & 2024 & ViTract & Interactive shape estimation \\
Dutta et al. & 2024 & Articulated object property learning & Articulated manipulation \\
Dutta et al. & 2025 & Predictive visuo-tactile interaction & Predictive physical inference \\
Murali et al. & 2025 & Shared visuo-tactile perception & Robust pose estimation \\
Higuera et al. & 2025 & Sparsh & Self-supervised tactile learning \\
Yang et al. & 2025 & AnyRotate & Dexterous in-hand manipulation \\
TacSL & 2025 & Tactile simulation and learning & Sim-to-real transfer \\
Zhou et al. & 2026 & TouchWorld~\cite{Zhou2026} & Predictive tactile manipulation \\
Huang et al. & 2026 & ViTacWorld~\cite{Huang2026} & Visuo-tactile world modeling \\
Qin et al. & 2026 & DexTouch-WM~\cite{Qin2026} & Human-to-robot tactile prediction \\
\bottomrule
\end{tabularx}
\end{table*}

\section{Benchmarking and evaluation}\label{benchmarking-and-evaluation}

\subsection{Limitations of existing evaluation methodologies}\label{limitations-of-existing-evaluation-methodologies}

A central obstacle to scientific progress is the absence of sufficiently standardized evaluation methodologies across tactile manipulation systems.

Existing publications report diverse metrics, including tactile recognition accuracy, force estimation error, grasp success, manipulation time, and object pose error.

These metrics do not necessarily reveal how tactile sensing contributes to overall manipulation performance.

For example, a highly accurate tactile representation may provide limited practical benefits if the task can already be completed using vision and proprioception. Conversely, a comparatively simple tactile sensor may produce substantial improvements when the robot operates under occlusion or unpredictable contact conditions.

\subsection{Proposed unified evaluation framework}\label{proposed-unified-evaluation-framework}

\begin{table*}[!t]
\centering\footnotesize
\caption{Proposed unified evaluation framework}
\begin{tabularx}{\textwidth}{@{}YY@{}}
\toprule
\textbf{Evaluation dimension} & \textbf{Recommended metrics} \\
\midrule
Tactile perception & Force, contact location and property estimation error \\
Grasp stability & Slip frequency, recovery rate, excessive force \\
Manipulation & Task success, completion time, pose accuracy \\
Object safety & Damage rate, peak pressure and deformation \\
Generalization & Performance on unseen objects and tasks \\
Sensor transfer & Performance across heterogeneous sensors \\
Embodiment transfer & Performance across different hands and robots \\
Learning efficiency & Training interactions and demonstration requirements \\
Predictive accuracy & Contact-state and object-state prediction errors \\
Computational efficiency & Latency, memory and energy consumption \\
Physical robustness & Performance under disturbances and sensor degradation \\
Reliability & Failure distributions and repeated-trial consistency \\
\bottomrule
\end{tabularx}
\end{table*}

\subsection{Measuring tactile information utility}\label{measuring-tactile-information-utility}

We propose a normalized tactile utility metric:

\[U_\tau=\frac{S_{VPT}-S_{VP}}{1-S_{VP}+\epsilon}\]

where \(S_{VPT}\) denotes task success using vision, proprioception, and touch, while \(S_{VP}\) represents success without tactile feedback.

The metric estimates the proportion of remaining performance headroom recovered through tactile sensing. Negative values indicate performance degradation.

For example:

\begin{figure}[!t]
\centering
\begin{tabular}{lr}
Success without touch & 60\%\\
Success with touch & 85\%\\
\hline
Absolute improvement & +25 pp\\
Normalized tactile utility & 62.5\%
\end{tabular}
\caption{Illustrative values, not experimental results. The proposed metric should be reported together with absolute success rates and confidence intervals.}
\end{figure}

This metric is a proposed formulation rather than an established benchmark. Its practical validity would require empirical investigation, particularly when baseline performance approaches saturation.

\subsection{Recommended manipulation benchmark suite}\label{recommended-manipulation-benchmark-suite}

\begin{table*}[!t]
\centering\footnotesize
\caption{Recommended manipulation benchmark suite}
\begin{tabularx}{\textwidth}{@{}YY@{}}
\toprule
\textbf{Benchmark task} & \textbf{Primary capability evaluated} \\
\midrule
Grasping objects with unknown friction & Adaptive grasp regulation \\
Lifting objects with hidden mass distributions & Physical property inference \\
In-hand object rotation & Dexterity \\
Handling transparent objects & Multimodal perception \\
Manipulating objects in clutter & Occlusion robustness \\
Manipulating soft objects & Deformation-aware control \\
Opening unfamiliar mechanisms & Articulation inference \\
Peg-in-hole insertion & Contact-rich precision \\
Recovering from external disturbances & Reactive tactile control \\
Manipulating unseen objects & Generalization \\
Transferring policies between robotic hands & Embodiment independence \\
\bottomrule
\end{tabularx}
\end{table*}

\section{Open scientific challenges}\label{open-scientific-challenges}

\subsection{Sensor-independent physical representations}\label{sensor-independent-physical-representations}

Most tactile learning methods remain dependent on specific observation formats and sensor architectures.

A generalizable tactile representation should describe the underlying physical interaction rather than the measurement technology through which it was observed.

This requires the integration of sensor calibration, morphology-aware representation learning, and physically grounded latent variables.

\subsection{From object recognition to physical understanding}\label{from-object-recognition-to-physical-understanding}

Object recognition answers the question of what an object is. Physical understanding addresses how the object will respond to interaction.

Robotic manipulation requires the latter.

Future tactile learning systems should estimate actionable physical properties and predict their consequences under candidate interactions.

\subsection{Generalization across robotic embodiments}\label{generalization-across-robotic-embodiments}

Different robotic hands exhibit substantial variations in morphology, contact surfaces, actuation, and tactile sensing coverage.

Generalizable tactile intelligence should transfer learned physical interaction knowledge across embodiments without requiring complete retraining.

This may require object-centric contact representations, morphology-conditioned policies, and shared physical world models.

\subsection{Long-horizon contact prediction}\label{long-horizon-contact-prediction}

Most contact prediction approaches address relatively short interaction horizons.

Complex manipulation requires predicting sequences of contact events, including grasp transitions, object reorientation, environmental contact, deformation, and recovery.

Accumulation of prediction errors remains a major challenge, motivating hierarchical predictive models and continual correction using sensory feedback.

\subsection{Data scarcity and physical interaction costs}\label{data-scarcity-and-physical-interaction-costs}

Unlike images or text, tactile observations generally require physical contact with the environment.

Large-scale tactile data acquisition therefore involves substantial hardware, time, calibration, and maintenance costs.

Potential solutions include human tactile demonstrations, shared sensor platforms, automated exploration, realistic simulation, self-supervised interaction learning, and synthetic trajectory generation.

\subsection{Energy-efficient tactile intelligence}\label{energy-efficient-tactile-intelligence}

Distributed tactile sensing can generate substantial quantities of data, particularly for humanoid robots equipped with large-area artificial skin.

Neuromorphic computing, event-driven sensing, sparse representations, and local tactile processing may reduce communication and computational requirements.

The work of Sandamirskaya et al.~and Liu et al.~provides relevant scientific foundations for this emerging research direction.

\subsection{Industrial reliability and scalability}\label{industrial-reliability-and-scalability}

Many state-of-the-art tactile manipulation approaches demonstrate promising laboratory performance but have not yet been comprehensively evaluated under industrial operating conditions.

Industrial systems require robust calibration, replaceable sensing components, repeatable physical interactions, safety assurance, continuous operation, and predictable maintenance requirements.

Closing the gap between academic demonstrations and sustained industrial deployment should become an explicit research objective.

\section{Research roadmap toward embodied tactile intelligence}\label{research-roadmap-toward-embodied-tactile-intelligence}

\textbf{Stage 1: Perceptual tactile intelligence}

Robust extraction of contact information, physical property estimation, and tactile object perception.

\textbf{Stage 2: Interactive tactile intelligence}

Information-driven exploration, active learning, and manipulation-oriented physical inference.

\textbf{Stage 3: Predictive tactile intelligence}

Action-conditioned modeling of future contact states, object dynamics, and physical consequences.

\textbf{Stage 4: Generalizable tactile intelligence}

Foundation models supporting heterogeneous sensing technologies, tasks, and robotic embodiments.

\textbf{Stage 5: Embodied tactile intelligence}

Continuous integration of perception, prediction, decision-making, manipulation, and lifelong sensorimotor learning.

The proposed roadmap represents a conceptual progression from extracting information through touch toward exploiting physical interaction as a mechanism for autonomous learning and intelligent behavior.

The ultimate objective is not simply to develop robots equipped with tactile sensors, but to develop robotic systems capable of understanding physical interactions and adapting their behavior through experience.

\section{Discussion}\label{discussion}

The evolution of tactile robotic manipulation reveals three major scientific transitions.

First, the field is moving from sensor-centric research toward task-centric physical interaction. Sensor resolution and classification accuracy remain important, but their relevance must ultimately be assessed through manipulation performance.

Second, tactile robotics is progressing from reactive contact regulation toward predictive physical reasoning. Anticipating the consequences of interaction may enable robots to prevent failures rather than merely responding to them.

Third, the emergence of tactile foundation models and world models introduces opportunities for transferring physical interaction knowledge across objects, environments, tasks, and embodiments.

Nevertheless, larger datasets and more complex neural networks do not automatically produce physically grounded intelligence. Generalization requires representations that capture relevant contact mechanics, account for uncertainty, preserve complementary sensory information, and support reliable control.

The historical development of active tactile learning, robust tactile descriptors, physical property inference, cross-modal knowledge transfer, and predictive interactive perception provides important foundations for addressing these challenges.

Future research should integrate these foundations with advances in large-scale representation learning, physics-informed modeling, hierarchical control, and efficient distributed tactile computation.

\section{Conclusion}\label{conclusion}

Tactile perception represents a fundamental capability for robotic manipulation in uncertain and contact-rich physical environments. This review has examined tactile sensing, physical object property inference, active and interactive perception, grasping, dexterous manipulation, deformable and articulated object interaction, multimodal learning, and emerging tactile foundation and world models.

A unified perception--prediction--action framework has been proposed to organize these research directions according to their roles within embodied sensorimotor intelligence.

The principal conclusion is that the advancement of tactile robotics requires a transition from isolated tactile perception and reactive feedback toward integrated, predictive, transferable, and continuously learning manipulation systems.

Achieving this objective will require sensor-independent physical representations, scalable tactile interaction datasets, action-conditioned world models, uncertainty-aware manipulation policies, standardized evaluation methodologies, and energy-efficient tactile computing.

Ultimately, embodied tactile intelligence should enable robots to acquire knowledge through physical interaction, understand and predict the behavior of objects, and exploit this understanding to perform robust, adaptive, and generalizable manipulation across diverse robotic embodiments.

\appendices
\section{Expanded manuscript sections incorporating your recent publications}\label{expanded-manuscript-sections-incorporating-your-recent-publications}

The following sections should replace or extend the corresponding sections of the first manuscript.

\subsection{Tactile data representations and sensor-independent learning}\label{tactile-data-representations-and-sensor-independent-learning}

The effectiveness of tactile robotic manipulation depends not only on sensing capabilities but also on how physical interaction information is represented, processed, and integrated into decision-making. Tactile observations are inherently heterogeneous, encompassing scalar measurements, spatial pressure distributions, multidimensional force vectors, optical deformation fields, vibration signals, and distributed spatiotemporal events.

Early approaches to tactile representation learning focused on handcrafted descriptors that preserved discriminative physical information under varying exploration conditions (Kaboli et al., 2015; Kaboli and Cheng, 2018)~\cite{K01,K02,K04,K12}. Subsequent work investigated the reuse and transfer of tactile knowledge across objects and exploration strategies (Kaboli et al., 2016, 2018; Feng et al., 2018)~\cite{K06,K10,K11}.

More recently, Albini, Kaboli, Cannata, and Maiolino (2025)~\cite{K33} investigated the relationship between tactile hardware, data structures, and computational perception, identifying six commonly employed representation structures. Their analysis highlights that the selection of tactile representations directly influences the information available for downstream robotic tasks.

This perspective is particularly relevant to emerging tactile foundation models, including Sparsh, T3, UniTouch, and AnyTouch, which investigate reusable representations across sensing configurations and perception tasks.

However, generalization across different vision-based tactile sensors should not be confused with generalization across fundamentally different transduction technologies. A comprehensive tactile intelligence framework should accommodate optical, capacitive, piezoresistive, magnetic, piezoelectric, and distributed multimodal sensing.

\subsection{Action-conditioned tactile surface perception}\label{action-conditioned-tactile-surface-perception}

Surface perception requires robotic systems to distinguish intrinsic physical properties from variations caused by exploratory actions.

Traditional approaches to texture recognition frequently assume controlled contact forces, sliding velocities, and exploration trajectories. Such assumptions limit practical applicability in unstructured manipulation scenarios.

Kaboli and Cheng (2018)~\cite{K12} addressed this challenge through robust tactile descriptors for object discrimination. Extending this research direction, Dutta, Massalim, Burdet, and Kaboli (2025)~\cite{K31} introduced TacSER and an action-conditioned latent filtering approach for generalizable robotic surface perception.

TacSER establishes a connection between tactile representation learning and action-dependent sensory inference, emphasizing the importance of accounting for robot behavior when interpreting tactile measurements.

This research direction is fundamental to tactile-based manipulation because surface characteristics influence frictional interaction, grasp selection, contact stability, and adaptive manipulation strategies.

Future models should extend surface perception toward the joint estimation of texture, friction, compliance, adhesion, and their uncertainty under changing contact conditions.

\subsection{Active physical object understanding}\label{active-physical-object-understanding}

Physical object understanding extends beyond semantic recognition and geometric reconstruction. A robot must estimate how an object responds to external forces, changes in contact configuration, deformation, and manipulation actions.

Early studies investigated active tactile object learning, object discrimination, center-of-mass inference, and knowledge transfer using multimodal robotic skin (Kaboli et al., 2017, 2018, 2019; Yao et al., 2017)~\cite{K08,K09,K10,K11,K13}.

Dutta, Burdet, and Kaboli (2023)~\cite{K23} subsequently introduced a visuo-tactile interactive inference framework incorporating differentiable filtering to estimate unknown physical properties through purposeful interaction.

Their subsequent work, published in IEEE Transactions on Robotics in 2025~\cite{K30}, extended this direction toward predictive interactive perception, establishing a connection between physical property estimation, learned interaction dynamics, and information-driven exploration.

Complementary research includes ViTract (Dutta et al., 2024)~\cite{K25}, which investigates active visuo-tactile shape perception, and predictive cross-modal perception for object exploration (Dutta et al., 2024)~\cite{K27}.

Together, these studies illustrate an important transition from independent property recognition toward integrated physical object understanding through interaction.

\subsection{Cross-modal physical inference and causal tactile learning}\label{cross-modal-physical-inference-and-causal-tactile-learning}

Cross-modal learning has traditionally emphasized the alignment of visual and tactile representations. Although such alignment facilitates knowledge transfer, it does not necessarily capture how beliefs about physical properties evolve during manipulation.

Dutta et al.~(2026)~\cite{K35} introduced the Cross-Modal Latent Filter (CMLF), which learns structured latent physical states and integrates visual and tactile evidence through sequential probabilistic inference.

The framework investigates bidirectional transfer of information between visual and tactile modalities, including perceptual coupling phenomena inspired by human multisensory perception.

This contribution provides a complementary perspective to existing multimodal foundation models, particularly regarding:

\begin{itemize}
\tightlist
\item
  Sequential physical property inference.
\item
  Action-dependent sensory observations.
\item
  Uncertainty-aware multimodal integration.
\item
  Bidirectional cross-modal knowledge transfer.
\item
  Physically grounded latent representations.
\end{itemize}

Nevertheless, future work should investigate whether such representations provide consistent improvements across diverse tactile technologies, robotic embodiments, long-horizon manipulation tasks, and previously unseen physical environments.

\subsection{Visuo-tactile manipulation of rigid and articulated objects}\label{visuo-tactile-manipulation-of-rigid-and-articulated-objects}

Robotic interaction with unfamiliar objects requires continuous estimation of geometry, pose, physical properties, and motion constraints.

Murali, Porr, and Kaboli (2025)~\cite{K29} introduced a shared visuo-tactile perception framework in which multiple robots collaboratively estimate object configurations in cluttered environments. The approach demonstrates the potential of cooperative physical perception for estimating the pose and scale of unfamiliar objects.

A complementary direction is the manipulation of articulated objects, whose internal kinematic structure may be initially unknown.

Dutta, Burdet, and Kaboli (2024)~\cite{K37} investigated interactive visuo-tactile learning for articulated object property estimation.

Murali and Kaboli (2025)~\cite{K36} subsequently introduced ArtReg, combining visuo-tactile point-cloud registration, nonlinear state estimation, purposeful physical interactions, and closed-loop manipulation of unfamiliar articulated objects.

ArtReg demonstrates the integration of object tracking, articulation discovery, and manipulation control without requiring complete prior object models.

These contributions highlight the importance of combining perception and control within a common interaction framework rather than treating object reconstruction and manipulation as independent problems.

\subsection{Distributed tactile sensing and computational efficiency}\label{distributed-tactile-sensing-and-computational-efficiency}

Generalizable tactile manipulation requires sensing architectures capable of supporting a wide range of contact geometries and robotic embodiments.

Devillard et al.~(2025)~\cite{K32} investigated modular multilayer electronic skin for robotic applications, complementing earlier research on multimodal artificial skin and neuro-inspired tactile systems.

At the computational level, Fumelli, Dutta, and Kaboli (2024)~\cite{K28} investigated tactile hand gesture recognition, while Clerico et al.~(2025)~\cite{K34} examined edge learning and inference using analog resistive memory technology.

Although gesture recognition does not directly constitute object manipulation, these studies provide relevant insights into efficient processing of tactile information.

Together with earlier work on neuromorphic robotic computing (Sandamirskaya et al., 2022)~\cite{K17}, they motivate distributed tactile architectures in which sensing, representation learning, and local contact processing are closely integrated.

\section{Revised abstract for the comprehensive review}\label{revised-abstract-for-the-comprehensive-review}

\textbf{Title: Tactile Intelligence for Robotic Object Manipulation: From Contact Perception to Generalizable Embodied World Models}

Robotic manipulation in unstructured physical environments requires the ability to perceive, understand, predict, and regulate interactions with objects whose geometric and physical properties are often unknown. Despite remarkable advances in visual perception, robot learning, and foundation models, reliable contact-rich manipulation remains challenging due to uncertainties in friction, compliance, mass distribution, contact dynamics, deformation, articulation, and environmental constraints. Tactile sensing provides direct access to local physical interactions, enabling robots to acquire complementary information that cannot be reliably inferred from vision alone.

This review presents a comprehensive analysis of tactile-based robotic object manipulation, covering developments from 2014 to 2026 alongside foundational earlier research. A unified functional taxonomy is introduced to connect tactile sensing, physically grounded representations, active and interactive perception, multimodal physical inference, predictive modeling, sensorimotor learning, and adaptive manipulation control. The review examines analytical, learning-based, and hybrid approaches across grasping, dexterous in-hand manipulation, nonprehensile manipulation, deformable and articulated object manipulation, contact-rich assembly, and whole-body manipulation.

Particular attention is devoted to the transition from sensor-specific tactile perception toward transferable and action-conditioned representations, tactile foundation models, vision--language--action architectures, and predictive embodied world models. Furthermore, the review critically examines existing datasets, simulation frameworks, benchmarking methodologies, computational requirements, and limitations in cross-sensor, cross-task, and cross-embodiment generalization.

Based on this synthesis, a research roadmap is proposed toward generalizable embodied tactile intelligence, in which robotic systems continuously acquire, integrate, predict, and exploit physical interaction information to achieve robust, adaptive, efficient, and autonomous manipulation across diverse physical environments.

\textbf{Index Terms---} Tactile robotics, robotic manipulation, physical AI, embodied intelligence, active perception, visuo-tactile learning, dexterous manipulation, physical property inference, tactile foundation models, tactile world models.

\section{Core publications and their placement in the manuscript}
The table includes 36 candidate works, including methodological and peripheral contributions. Two entries may need exclusion or consolidation following full-text screening.
\begin{table*}[!t]
\centering\footnotesize
\caption{Core publications and their placement in the manuscript}
\begin{tabularx}{\textwidth}{@{}llYY@{}}
\toprule
\textbf{Ref.} & \textbf{Year} & \textbf{Publication (abbreviated title)} & \textbf{Manuscript section} \\
\midrule
K01~\cite{K01} & 2014 & Humanoids Learn Object Properties from Robust Tactile Feature Descriptors & Tactile physical perception \\
K02~\cite{K02} & 2015 & In-Hand Object Recognition via Texture Properties & In-hand perception \\
K03~\cite{K03} & 2015 & Dexterous Hands Learn to Re-Use Past Experience & Tactile transfer learning \\
K04~\cite{K04} & 2015 & Humanoids Learn Touch Modalities Identification & Multimodal tactile representation \\
K05~\cite{K05} & 2015 & New Materials and Advances in Making Electronic Skin & Tactile sensing hardware \\
K06~\cite{K06} & 2016 & Re-Using Prior Tactile Experience & Continual and transfer learning \\
K07~\cite{K07} & 2016 & Tactile-Based Manipulation of Deformable Objects with Dynamic Center of Mass & Deformable object manipulation \\
K08~\cite{K08} & 2017 & Tactile-Based Framework for Active Object Learning and Discrimination & Active tactile perception \\
K09~\cite{K09} & 2017 & Tactile-Based Object Center of Mass Exploration and Discrimination & Physical property inference \\
K10~\cite{K10} & 2018 & Active Tactile Transfer Learning & Knowledge transfer \\
K11~\cite{K11} & 2018 & Active Prior Tactile Knowledge Transfer & Active learning \\
K12~\cite{K12} & 2019 & Robust Tactile Descriptors & Sensor representation \\
K13~\cite{K13} & 2019 & Tactile-Based Active Object Learning and Discrimination & Interactive perception \\
K14~\cite{K14} & 2020 & A Review of Tactile Information & Foundations and existing reviews \\
K15~\cite{K15} & 2021 & Active Visuo-Tactile Point Cloud Registration & Object pose estimation \\
K16~\cite{K16} & 2021 & Empirical Evaluation of Information Gain Criteria & Information-driven exploration \\
K17~\cite{K17} & 2022 & Neuromorphic Computing Hardware and Cognitive Architectures & Efficient tactile computation \\
K18~\cite{K18} & 2022 & Neuro-Inspired Electronic Skin for Robots & Distributed tactile sensing \\
\bottomrule
\end{tabularx}
\end{table*}
\begin{table*}[!t]
\centering\footnotesize
\caption{Core publications and their placement in the manuscript (continued)}
\begin{tabularx}{\textwidth}{@{}llYY@{}}
\toprule
\textbf{Ref.} & \textbf{Year} & \textbf{Publication (abbreviated title)} & \textbf{Manuscript section} \\
\midrule
K19~\cite{K19} & 2022 & Active Visuo-Tactile Interactive Robotic Perception in Dense Clutter & Manipulation under occlusion \\
K20~\cite{K20} & 2022 & Deep Active Cross-Modal Visuo-Tactile Transfer Learning & Multimodal learning \\
K21~\cite{K21} & 2022 & Fitting Graphs & Geometric registration \\
K22~\cite{K22} & 2023 & Graph-Based Maximum Consensus Estimation & Robust geometric perception \\
K23~\cite{K23} & 2023 & Push to Know! & Predictive interactive perception \\
K24~\cite{K24} & 2023 & Touch If It's Transparent! & Transparent object manipulation \\
K25~\cite{K25} & 2024 & ViTract & Active object reconstruction \\
K26~\cite{K26} & 2024 & Visuo-Tactile Goal-Driven Manipulation and Tracking of Novel Articulated Objects & Articulated object manipulation \\
K27~\cite{K27} & 2024 & Predictive Cross-Modal Perception for Object Exploration & Predictive multimodal learning \\
K28~\cite{K28} & 2024 & Advancements in Tactile Hand Gesture Recognition & Tactile representation learning \\
K29~\cite{K29} & 2025 & Shared Visuo-Tactile Interactive Perception & Collaborative tactile perception \\
K30~\cite{K30} & 2025 & Predictive Visuo-Tactile Interactive Perception & Physical world modeling \\
K31~\cite{K31} & 2025 & TacSER and Action-Conditioned Latent Filter & Action-conditioned representation \\
K32~\cite{K32} & 2025 & Modular, Multi-Layer e-Skin & Distributed tactile hardware \\
K33~\cite{K33} & 2025 & Representing Data in Robotic Tactile Perception & Sensor-independent representation \\
K34~\cite{K34} & 2025 & Edge Training and Inference with Analog ReRAM & Energy-efficient tactile intelligence \\
K35~\cite{K35} & 2026 & Cross-Modal Visuo-Tactile Object Perception & Structured multimodal physical inference \\
K36~\cite{K36} & 2026 & ArtReg & Closed-loop articulated manipulation \\
\bottomrule
\end{tabularx}
\end{table*}
I would additionally include your 2024 CoRL workshop paper, \emph{Interactive Visuo-Tactile Learning to Estimate Properties of Articulated Objects}, which appears on the RoboTac publication website but is missing from your supplied list.~\cite{K37}

\section{Scientific framework for the complete review}
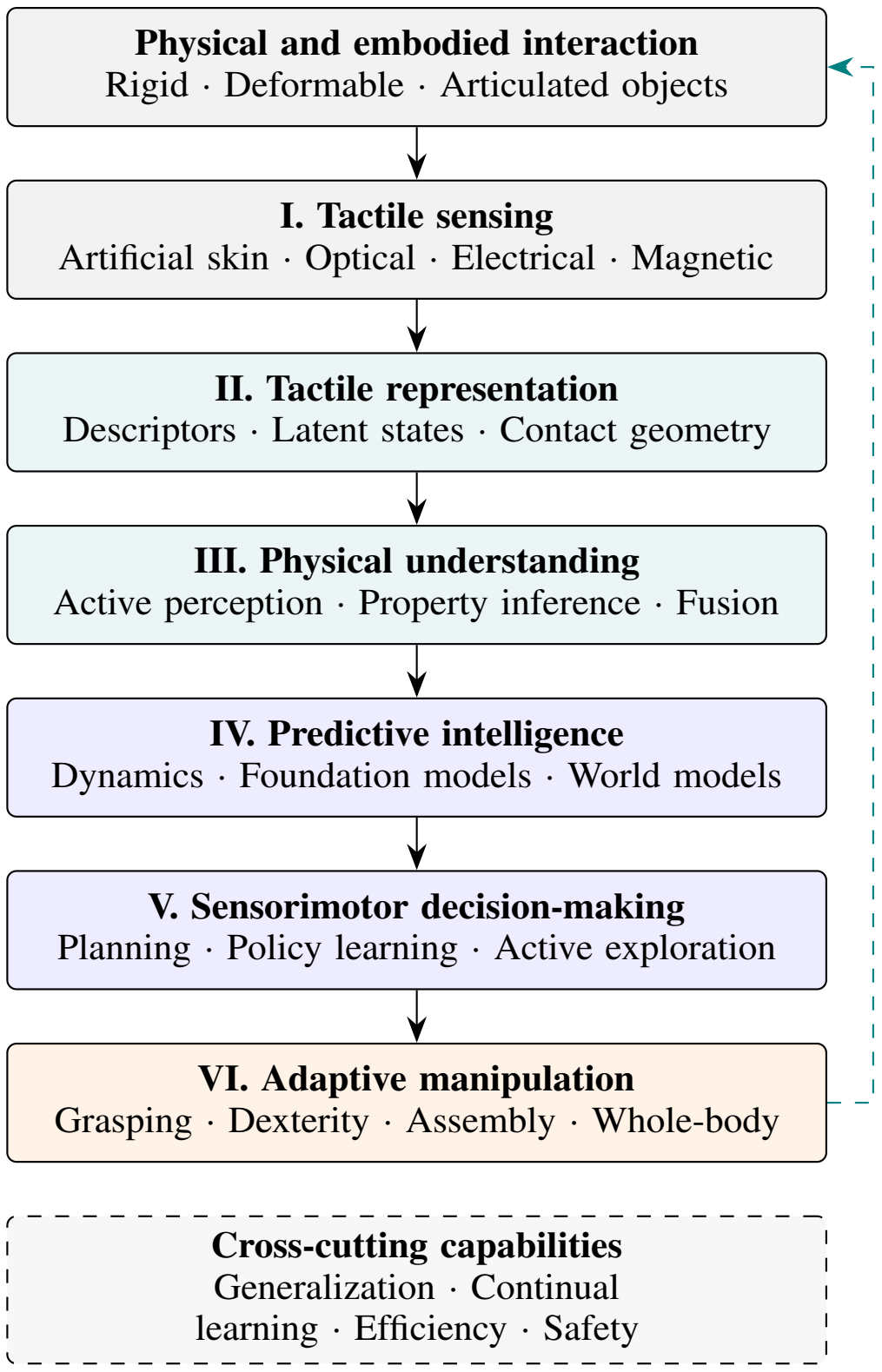
\begin{figure}[!t]
\centering
\begin{tikzpicture}[node distance=4mm,every node/.style={font=\footnotesize,align=center},block/.style={draw,rounded corners=2pt,text width=6.0cm,minimum height=9mm},arr/.style={-{Stealth[length=2mm]}}]
\node[block,fill=black!5] (a) {\textbf{Physical and embodied interaction}\\ Rigid $\cdot$ Deformable $\cdot$ Articulated objects};
\node[block,fill=black!5,below=of a] (b) {\textbf{I. Tactile sensing}\\ Artificial skin $\cdot$ Optical $\cdot$ Electrical $\cdot$ Magnetic};
\node[block,fill=teal!8,below=of b] (c) {\textbf{II. Tactile representation}\\ Descriptors $\cdot$ Latent states $\cdot$ Contact geometry};
\node[block,fill=teal!8,below=of c] (d) {\textbf{III. Physical understanding}\\ Active perception $\cdot$ Property inference $\cdot$ Fusion};
\node[block,fill=blue!7,below=of d] (e) {\textbf{IV. Predictive intelligence}\\ Dynamics $\cdot$ Foundation models $\cdot$ World models};
\node[block,fill=blue!7,below=of e] (f) {\textbf{V. Sensorimotor decision-making}\\ Planning $\cdot$ Policy learning $\cdot$ Active exploration};
\node[block,fill=orange!10,below=of f] (g) {\textbf{VI. Adaptive manipulation}\\ Grasping $\cdot$ Dexterity $\cdot$ Assembly $\cdot$ Whole-body};
\foreach \x/\y in {a/b,b/c,c/d,d/e,e/f,f/g}{\draw[arr] (\x)--(\y);}
\draw[arr,dashed,teal] (g.east)--++(0.35,0)|-(a.east);
\node[block,dashed,fill=black!3,below=of g] {\textbf{Cross-cutting capabilities}\\ Generalization $\cdot$ Continual learning $\cdot$ Efficiency $\cdot$ Safety};
\end{tikzpicture}
\caption{Proposed scientific taxonomy for the review. The six functional layers are connected through continuous physical interaction and learning.}
\end{figure}

\FloatBarrier
\bibliographystyle{IEEEtran}
\nocite{*}
\bibliography{references}
\end{document}